\documentclass[runningheads]{llncs}
\usepackage[T1]{fontenc}
\usepackage{graphicx}
\usepackage[table]{xcolor}
\usepackage{booktabs}
\usepackage{amsmath,amssymb}
\usepackage{array}
\usepackage{tikz}
\usetikzlibrary{arrows.meta,positioning,calc}
\usepackage{algorithm}
\usepackage[noend]{algpseudocode}
\usepackage[hidelinks]{hyperref}
\usepackage{microtype}
\newcommand{\Dec}{\operatorname{Dec}}
\newcommand{\Rel}{\operatorname{Rel}}
\newcommand{\TRUE}{\mathsf{TRUE}}
\newcommand{\FALSE}{\mathsf{FALSE}}
\newcommand{\UNK}{\mathsf{UNKNOWN}}

\begin{document}

\title{Which Facts Deserve a Second Look? Certificate-Guided
Evidence Reinspection for Neuro-Symbolic LLM Reasoning}

\titlerunning{Which Facts Deserve a Second Look?}

\author{
    Nghia Quang Nguyen\inst{1,*} \and
    Hoang-Loc Cao\inst{2,*,\dagger} \and
    Truong Thanh Hung Nguyen\inst{2,\dagger} \and
    Tai Le Quy\inst{3} \and
    Duc-Lung Vu\inst{1} \and
    Hung Cao\inst{2,\dagger}
}

\authorrunning{N. Q. Nguyen et al.}

\institute{
    University of Information Technology, VNU-HCM,
    Ho Chi Minh City, Vietnam
    \and
    University of New Brunswick, Fredericton, NB, Canada
    \and
    University of Koblenz, Koblenz, Germany
}

\maketitle

\begingroup
\renewcommand{\thefootnote}{$*$}
\footnotetext{These authors contributed equally to this work.}
\renewcommand{\thefootnote}{$\dagger$}
\footnotetext{Corresponding authors:
chloc22@clc.fitus.edu.vn (Hoang-Loc Cao);
hung.ntt@unb.ca (Truong Thanh Hung Nguyen);
hung.cao@unb.ca (Hung Cao).}
\endgroup

\begin{abstract}
A symbolic engine can apply a rule exactly and still reach the wrong decision if a language model misreads the evidence. We introduce AGER, a certificate-guided framework for evidence reinspection. Its certification engine, AskCert, evaluates Boolean rules over all completions of partial evidence. It returns a subset-minimal certificate for a decided outcome, or the decision-relevant unknowns for an undecided one. AGER reinspects these facts against the original text, distinguishes quoted assignments from assumptions, and certifies the updated decision under the same rule. Across five legal and regulatory tasks and two open-weight 8--9B models, AGER achieves the highest accuracy in all ten task--model settings and the highest macro-F1 in nine, with accuracy gains of 1.1--12.8 percentage points over the strongest baseline in each setting. On two ablation tasks, combining both reinspection modes improves accuracy by 6.0--6.4 percentage points over no reinspection. Certificate-guided selection matches or exceeds exhaustive reinspection in accuracy while revisiting 24--31\% fewer atoms and using 6--8\% fewer tokens.

\keywords{Neuro-symbolic reasoning \and Evidence reinspection \and Legal and regulatory compliance}
\end{abstract}

\section{Introduction}
\label{sec:intro}

A system can apply a rule correctly and still make the wrong decision.
A court case may turn on whether a statement was made outside the current proceeding. A regulatory decision may turn on whether an AI system is used for a particular purpose.
In both cases, the decision depends on how the system reads the text.
Prompting methods such as chain-of-thought (CoT)~\cite{wei2022cot,kojima2022zeroshot}, self-consistency~\cite{wang2023selfconsistency}, and self-refinement~\cite{madaan2023selfrefine} handle evidence and inference in one free-text response, so an error is hard to trace to either step.
Neuro-symbolic pipelines divide the work. A large language model (LLM) extracts the facts, and a symbolic engine applies the rule~\cite{pan2023logiclm,nguyen2026pythen}.
The engine can execute the rule exactly, but the extraction step remains fallible.

Extraction can also leave a fact unresolved.
A closed-world rule engine treats unassigned facts as false~\cite{nguyen2026pythen}.
Keeping them unknown makes the gap explicit, but it can leave a decision open even when the text contains enough information to settle it. Models can also overlook available evidence in question answering~\cite{joren2025sufficient}.
Asking the model to reconsider the whole case leaves the model to decide what to check again.
We instead ask the rule engine: \textbf{\emph{which facts deserve a second look?}}

A decision certificate identifies a subset-minimal set of factual judgments sufficient for an outcome under the encoded rule~\cite{darwiche2020reasons,ignatiev2019abduction}. If that outcome disagrees with a reference reading under the same rule, the certificate contains at least one incorrect or unsupported assignment relative to that reading. For undecided cases, the rule identifies the unknowns that can change the outcome. Together, these signals turn formal explanations into concrete targets for evidence refinement.

We implement this approach in \textbf{AGER} (AskCert-Guided Evidence Reinspection), whose certification engine, \textbf{AskCert}, evaluates acyclic Boolean rule programs under partial evidence. Our contributions are:
\begin{enumerate}
  \item We formalize decision locality and error localization under completion-based semantics. AskCert computes certificates and decision-relevant unknowns using reduced ordered binary decision diagrams (ROBDDs; Sects.~\ref{sec:problem} and~\ref{sec:c2}). Code: \url{https://github.com/loc110504/askcert}.
  \item We develop AGER, a neuro-symbolic refinement framework that combines certificate verification and unknown resolution with re-certification and fact-level provenance (Sect.~\ref{sec:method}).
  \item Across five tasks and two open-weight LLMs, AGER achieves the highest accuracy in all ten settings. On two ablation tasks, certificate-guided selection matches or exceeds exhaustive reinspection with fewer atoms and tokens (Sect.~\ref{sec:results}).
\end{enumerate}

\section{Related Work}
\label{sec:related}

\textbf{LLMs with symbolic solvers.}
Logic-LM, LINC, and SatLM translate a problem into a formal language and use a solver or theorem prover to draw a conclusion~\cite{pan2023logiclm,olausson2023linc,ye2023satlm}.
Logic-LM++ revises the symbolic formulation itself~\cite{kirtania2024logiclmpp}.
PYTHEN provides a JSON format for legal rule programs~\cite{nguyen2026pythen}, and Ulizko et al.\ derive a grounded extension from source-linked LLM extractions~\cite{ulizko2026proof}.
AGER keeps the symbolic formulation fixed during case evaluation and revises the factual assignments that the engine uses.

\textbf{Selecting what to verify.}
Chain-of-Verification asks an LLM to write its own verification questions~\cite{dhuliawala2024cove}.
OpenIKLR uses a solver to locate reasoning gaps and an LLM to propose missing premises from its world knowledge~\cite{mo2026openworld}.
AGER draws its targets from a certificate or from the essential variables of a partially evaluated rule.
The LLM returns to the original case text to check accepted judgments or resolve unknown facts.

\textbf{Legal rule application.}
LegalBench and PrivaCI-Bench include tasks that evaluate legal rule application and regulatory compliance~\cite{guha2023legalbench,li2025privaci}.
Blair-Stanek et al.\ show that GPT-3 makes errors on simple synthetic statutes~\cite{blairstanek2023gpt3}.
Legal syllogism prompting frames the statute and case facts as major and minor premises~\cite{jiang2023syllogism}.
Chain of Logic breaks a rule into elements, asks the LLM to evaluate each one, and then uses the LLM to combine the answers~\cite{servantez2024chain}.
Argumentative LLMs derive verdicts from generated arguments that people can inspect and contest~\cite{freedman2025argllm,cao2026acal}.
AGER uses the encoded rule both to combine factual judgments and to select judgments for review.

\textbf{Formal explanations and incomplete information.}
Shih et al.\ compute prime-implicant explanations for classifiers represented as ordered binary decision diagrams~\cite{shih2018symbolic}.
Ignatiev et al.\ derive subset-minimal abductive explanations~\cite{ignatiev2019abduction}, and Darwiche and Hirth distinguish sufficient, necessary, and complete reasons for a decision~\cite{darwiche2020reasons}.
AGER uses the same kind of sufficient reason to select evidence for review, update the accepted facts, and certify the outcome again.
Its treatment of incomplete information follows supervaluation semantics~\cite{vfraassen1966}.
AskCert represents the Boolean rule as an ROBDD~\cite{bryant1986} and evaluates it after fixing the known values.
Selective prediction can abstain on uncertain cases~\cite{kamath2020selective}.
In AGER, an unresolved decision instead gives the model a specific set of facts to check.

\section{Problem Formulation}
\label{sec:problem}

\subsection{Rule Application with Incomplete Evidence}
\label{sec:formal}

An LLM extracts evidence from case $x$, and a symbolic engine evaluates a fixed \emph{rule card} $(A,R,g)$ that consists of Boolean factual atoms $A$, an acyclic rule program $R$, and a goal $g$ compiled into $f_g:\{0,1\}^{A}\rightarrow\{0,1\}$.
Evidence is a partial assignment $K:A\rightharpoonup\{0,1\}$, and unassigned atoms remain unknown. Its completions are $\Omega(K)=\{w\in\{0,1\}^{A}:w(a)=K(a)\ \forall a\in\operatorname{dom}(K)\}$. Completion-based semantics~\cite{vfraassen1966} defines
\begin{equation}
\label{eq:dec}
\Dec(g,K)=
\begin{cases}
\TRUE, & \text{if }f_g(w)=1\text{ for every }w\in\Omega(K),\\
\FALSE, & \text{if }f_g(w)=0\text{ for every }w\in\Omega(K),\\
\UNK, & \text{otherwise}.
\end{cases}
\end{equation}

\subsection{Certificates and Decision-Relevant Unknowns}
\label{sec:certification_objects}

\paragraph{Certificates.}
If $s=\Dec(g,K)\in\{\TRUE,\FALSE\}$, a \emph{certificate} is a partial assignment $S\subseteq K$ (a set of atom--value pairs) with $\Dec(g,S)=s$.
It is \emph{subset-minimal} if removing any single pair makes $S$ insufficient, that is, $\Dec(g,S\setminus\{(a,v)\})\neq s$ for every $(a,v)\in S$.
Relative to $K$, such a certificate is a sufficient reason for the decision~\cite{darwiche2020reasons}, also called a prime-implicant or abductive explanation~\cite{shih2018symbolic,ignatiev2019abduction}.
Subset-minimality implies neither uniqueness nor minimum cardinality.

\paragraph{Decision-relevant unknowns.}
If $\Dec(g,K)=\UNK$, an unassigned atom is \emph{decision-relevant} if changing only its value changes the outcome for some completion of $K$:
\begin{equation}
\label{eq:relevance}
\begin{aligned}
\Rel(g,K)=\bigl\{a\in A\setminus\operatorname{dom}(K):\; &\exists w,w'\in\Omega(K),\ f_g(w)\neq f_g(w'),\\[-2pt]
&w\vert_{A\setminus\{a\}}=w'\vert_{A\setminus\{a\}}\bigr\}.
\end{aligned}
\end{equation}
These atoms are the essential variables of $f_g$ restricted to $\Omega(K)$.
They are the only unknowns that can affect the outcome while the accepted assignments stay fixed.

\begin{proposition}[Decision locality]\label{prop:locality}
Let $K$ be a partial assignment.
(i) If $s=\Dec(g,K)\neq\UNK$ and $S\subseteq K$ is a certificate, then every partial assignment $K'\supseteq S$ satisfies $\Dec(g,K')=s$.
(ii) If $\Dec(g,K)=\UNK$, then every extension $K'\supseteq K$ with $\Rel(g,K)\subseteq\operatorname{dom}(K')$ has a decided outcome.
\end{proposition}
\begin{proof}
For (i), $\Omega(K')\subseteq\Omega(S)$, over which $f_g$ is constant. For (ii), $f_g$ on $\Omega(K)$ depends only on the variables in $\Rel(g,K)$, so it is constant on $\Omega(K')\subseteq\Omega(K)$.
\end{proof}

\begin{corollary}[Error localization]\label{cor:localization}
Let the \emph{reference reading} $K^{\circ}$ be the partial assignment that a correct reader would accept from the case under the same rule specification.
If $s=\Dec(g,K)\neq\UNK$ with certificate $S$ and $\Dec(g,K^{\circ})\neq s$, then at least one pair in $S$ is absent from $K^{\circ}$.
That pair assigns a value that the reference reading contradicts or leaves unsupported.
\end{corollary}
\begin{proof}
If $S\subseteq K^{\circ}$, Proposition~\ref{prop:locality}(i) gives $\Dec(g,K^{\circ})=s$.
\end{proof}

These results provide two selection principles under a fixed rule. If a decided outcome disagrees with the reference reading, its certificate contains at least one incorrect or unsupported assignment. For an undecided outcome, assigning all relevant unknowns suffices to decide it while the accepted evidence stays fixed. For example, if $g=a\land b\land c$, accepting $a=b=1$ yields $\UNK$ with $\Rel(g,K)=\{c\}$. Adding $c=0$ then yields $\FALSE$ with certificate $\{c=0\}$.

\section{Proposed Method}
\label{sec:method}

\begin{figure}[!htbp]
\centering
\input{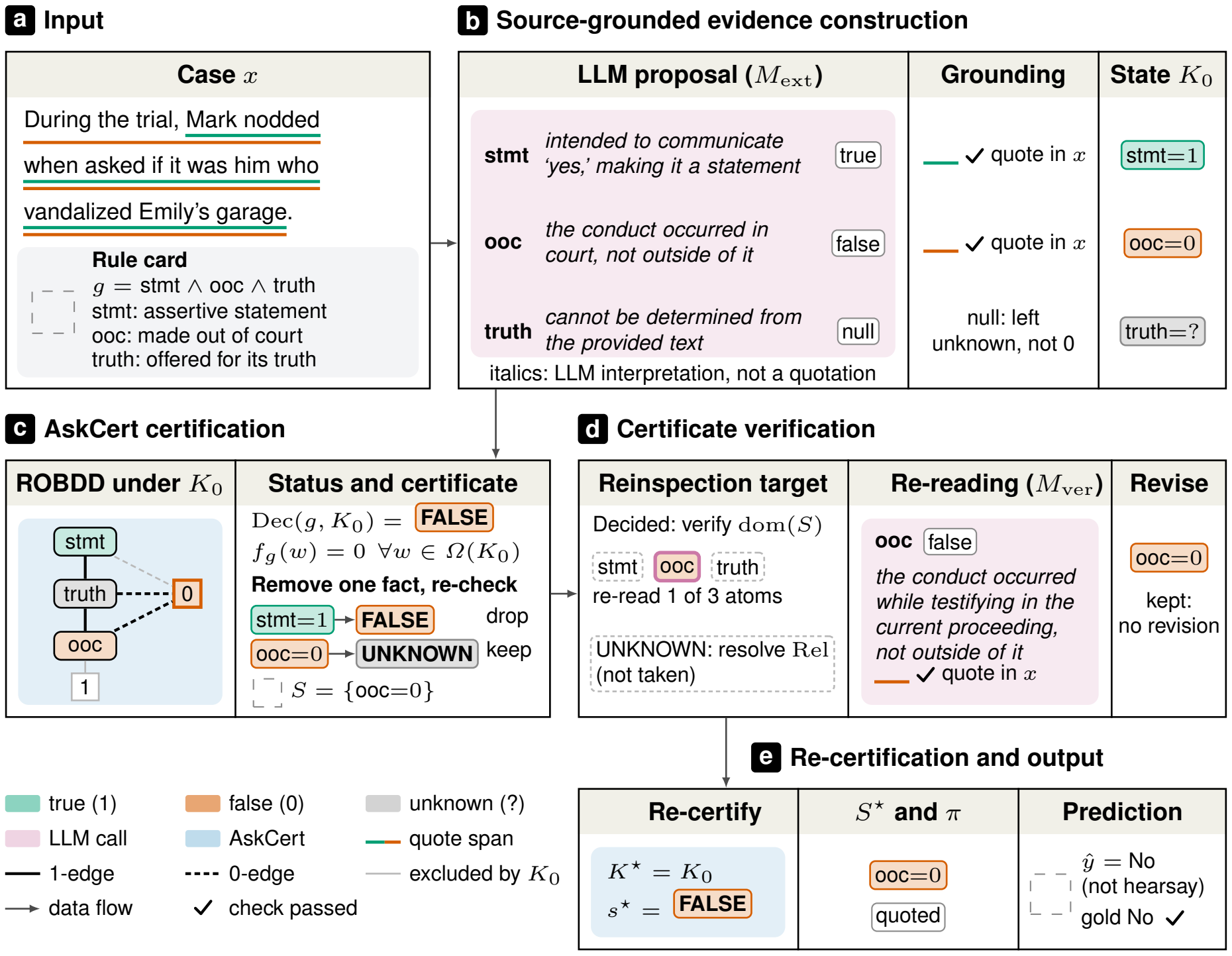}
\caption{Recorded LegalBench hearsay case: extraction (a--b), certification (c), targeted verification of $\mathsf{ooc}=0$ (d), and re-certification (e). The unchanged prediction agrees with the gold label.}
\label{fig:case}
\end{figure}

In AGER, AskCert selects what to revisit, and the LLM reinterprets the evidence (Fig.~\ref{fig:case}). After extraction and initial certification, \emph{certificate verification} checks the supporting assignments of decided cases, and \emph{unknown resolution} targets undecided cases, including those that verification leaves undecided. Each mode runs at most once, and AGER then re-certifies the decision with fact-level provenance.

\subsection{Source-Grounded Evidence Construction}
\label{sec:c1}

Given the case and the rule requirements, $M_{\mathrm{ext}}$ proposes for each atom a Boolean value or an unresolved status, a quotation, and an interpretation. Deterministic quotation matching constructs $(K_0,\pi_0)=\operatorname{Ground}_{x}(M_{\mathrm{ext}}(x,R,A))$, where $\pi_0$ records provenance. An accepted value is \emph{source-grounded} in a lexical sense: its verbatim quotation occurs in $x$. Missing values, invalid responses, and unmatched quotations leave atoms unassigned.

\subsection{AskCert: Formal Decision Certification}
\label{sec:c2}

AskCert returns $(s,S,Q)=\operatorname{AskCert}(R,g,K)$: status $s$ and certificate $S$ for decided goals, or $\UNK$ and relevant unknowns $Q=\Rel(g,K)$ otherwise. It compiles the goal into an ROBDD~\cite{bryant1986} and conditions it on $K$. A constant residual function yields $\TRUE$ or $\FALSE$. Otherwise, the status is $\UNK$, and the variables of the reduced residual diagram are exactly $\Rel(g,K)$. For a decided goal, greedy deletion in lexicographic atom order drops each assignment whose removal preserves the outcome, which gives a deterministic subset-minimal certificate.

Our test suite cross-checks outputs on small random rules against brute-force enumeration and an independent satisfiability modulo theories (SMT) checker. Exceeding a size or time limit raises a computational error, which is distinct from logical indeterminacy ($\UNK$).

\subsection{Certificate Verification and Unknown Resolution}
\label{sec:c3}

The decision status determines the targets: $\operatorname{dom}(S)$ for verification and $\Rel(g,K)$ for resolution.

\paragraph{Certificate verification.}
$M_{\mathrm{ver}}$ reassesses the assignments in $S$ against the case. AGER accepts changed values only with matching quotations ($\operatorname{Revise}_x$ in Algorithm~\ref{alg:ager}). Re-certification may preserve the outcome, reverse it, or return $\UNK$. An undecided result triggers unknown resolution with updated targets.

\paragraph{Unknown resolution.}
$M_{\mathrm{res}}$ proposes values for $Q$ from the case and the accepted evidence. AGER commits returned Boolean values as source-grounded if their quotations match, and otherwise as \emph{assumed} ($\operatorname{Commit}_x$). Because every case requires a prediction, AGER applies a \emph{targeted default}: each atom in $Q$ still unresolved after reinspection receives $0$ and the tag \texttt{assumed}.

\subsection{Re-Certification and Provenance-Aware Decisions}
\label{sec:algo}

AGER certifies the updated state $K^\star$ under the same rule, $(s^\star,S^\star,Q^\star)=\operatorname{AskCert}(R,g,K^\star)$. Each committed assignment carries a provenance tag $\pi(a)$: \texttt{quoted} (matching quotation), \texttt{revised} (changed during verification with a matching quotation), or \texttt{assumed} (no matching quotation). The output is $(\hat y,S^\star,\pi\vert_{\operatorname{dom}(S^\star)})$, with $\hat y=\operatorname{Label}(s^\star)$.

Algorithm~\ref{alg:ager} describes one goal. Multi-class and multi-label tasks use one Boolean goal per candidate label over shared atoms. AGER certifies goals from a shared evidence state, pools targets at each stage, and applies a deterministic label mapping to the final goal values.

\begin{algorithm}[tb]
\caption{Certificate-guided evidence reinspection for one goal}\label{alg:ager}
\small
\begin{algorithmic}[1]
\Require Case $x$; rule $(A,R,g)$; LLM roles $M_{\mathrm{ext}},M_{\mathrm{ver}},M_{\mathrm{res}}$; flag $\mathit{verify}$ (default on)
\State $(K,\pi)\gets\operatorname{Ground}_{x}(M_{\mathrm{ext}}(x,R,A))$
\State $(s,S,Q)\gets\operatorname{AskCert}(R,g,K)$
\If{$s\neq\UNK$ \textbf{and} $\mathit{verify}$} \Comment{certificate verification}
    \State $V\gets M_{\mathrm{ver}}(x,R,K,S)$
    \State $(K,\pi)\gets\operatorname{Revise}_{x}(K,\pi,V,S)$ \Comment{source-grounded changes only}
    \State $(s,S,Q)\gets\operatorname{AskCert}(R,g,K)$
\EndIf
\If{$s=\UNK$} \Comment{unknown resolution}
    \State $U\gets M_{\mathrm{res}}(x,R,K,Q)$
    \State $(K,\pi)\gets\operatorname{Commit}_{x}(K,\pi,U,Q)$ \Comment{grounded or explicitly assumed}
    \State $K(a)\gets0$, $\pi(a)\gets\texttt{assumed}$ for all $a\in Q\setminus\operatorname{dom}(K)$ \Comment{targeted default}
    \State $(s,S,Q)\gets\operatorname{AskCert}(R,g,K)$
\EndIf
\State \Return $(\operatorname{Label}(s),\ S,\ \pi\vert_{\operatorname{dom}(S)})$
\end{algorithmic}
\end{algorithm}

\begin{proposition}[Certified output]\label{prop:output}
If every AskCert call returns without a computational error, Algorithm~\ref{alg:ager} computes a decided status $s^\star\neq\UNK$ and returns a subset-minimal certificate $S^\star\subseteq K^\star$. Let $b^\star$ be $1$ if $s^\star=\TRUE$ and $0$ otherwise. Then $f_g(w)=b^\star$ for all $w\in\Omega(S^\star)$, and for each $(a,v)\in S^\star$ some $w\in\Omega(S^\star\setminus\{(a,v)\})$ has $f_g(w)\neq b^\star$.
\end{proposition}
\begin{proof}
Let $K_1$ be the state before unknown resolution. If $K_1$ is undecided, resolution and the targeted default assign all atoms of $Q=\Rel(g,K_1)$ without modifying $K_1$. Hence $K^\star\supseteq K_1$ and $Q\subseteq\operatorname{dom}(K^\star)$, so Proposition~\ref{prop:locality}(ii) gives a decided status. Otherwise, the status is already decided. Equation~\eqref{eq:dec} gives the constant value on $\Omega(S^\star)$, and subset-minimality ensures that deleting any pair admits a completion with the opposite value.
\end{proof}

The certificate is an independently checkable sufficient reason. Without AskCert or the LLM, a SAT solver can confirm that the conjunction of its atom--value assignments with $f_g\neq b^\star$ is unsatisfiable. Provenance separates quoted assignments from assumptions, so reviewers can check the cited evidence and the encoded rule separately.

\subsection{Complexity and Inference Cost}
\label{sec:complexity}

Let $n=|A|$, $k=|\operatorname{dom}(K)|$, and let $B$ be the number of internal nodes in the compiled ROBDD for one goal. AskCert compiles each card once and reuses it across cases. With constant-time assignment lookup and memoized conditioning, each pass takes $O(B+1)$ time, and greedy deletion requires at most $k$ additional passes. Thus certification costs $O((k+1)(B+1))$ time, $O(B+1)$ diagram space, and $O(k)$ assignment space per goal, excluding compilation. Algorithm~\ref{alg:ager} makes at most three AskCert calls per goal.

For a conjunction of $n$ atoms, $B=n$. In general, ROBDD size can grow exponentially in $n$, depending on the function and the variable order~\cite{bryant1986}. Deciding truth over all completions is co-NP-hard (tautology checking when $K=\emptyset$). AskCert therefore enforces a configurable node budget.

AGER makes at most three LLM calls per case (extraction, verification, resolution), batching all targets per stage across goals. Each reinspection call still sees the full case text but asks only about the selected facts.

\section{Experimental Setup}
\label{sec:experiments}

\paragraph{Benchmarks.}
We use four LegalBench~\cite{guha2023legalbench} tasks: hearsay (94 test cases; binary), personal jurisdiction (50; binary), successor liability (47; multi-label prediction over four exceptions to non-liability after an asset purchase), and Abercrombie (95; five trademark-distinctiveness classes). PrivaCI-Bench's EU AI Act task~\cite{li2025privaci} contains 450 synthetic cases, split equally among \emph{permit}, \emph{prohibit}, and \emph{not applicable}.

\paragraph{Methods.}
All methods use the same backbone and system prompt. Baselines are Direct (one call), CoT~\cite{wei2022cot} (one reasoning call), Self-Refine~\cite{madaan2023selfrefine} (two calls, one feedback cycle), Self-Consistency~\cite{wang2023selfconsistency} (majority vote over five CoT samples, abstaining on ties), and LLM+PYTHEN~\cite{nguyen2026pythen} (one true-atom extraction call, then backward chaining with PYTHEN v0.1.0 on the same rule cards, treating absent or underivable propositions as false).

\paragraph{Prompts and rule cards.}
For each task, the evaluated backbone drafts a card from the task description and revises it after a trial run on five training examples, adding brief clarifications for hearsay and personal jurisdiction. The training examples also inform the prompts and factual questions. We freeze cards and prompts before testing and use no fine-tuning or test-time demonstrations. AGER and LLM+PYTHEN use the cards.
Prompting baselines receive the task descriptions without the added clarifications or atom-specific questions. Table~\ref{tab:main_results} compares complete systems, and the ablations hold cards fixed.

\paragraph{Models and decoding.}
Qwen3.5-9B~\cite{qwen35card} and Llama-3.1-8B-Instruct~\cite{llama3herd} run locally in BF16 with frozen weights via vLLM~\cite{kwon2023vllm} on one NVIDIA GB10 (DGX Spark). The same backbone plays all three roles. We disable thinking where applicable, constrain fact extraction by schema, and use temperature $0$, top-$p=1$, seed $0$, and a 1,024-token generation cap per call. Self-Consistency uses temperature $0.7$, top-$p=0.95$, and five seeds. Random target selection averages ten seeds, and other configurations run once.

\paragraph{Metrics.}
We report accuracy and macro-F1 on full test sets. For successor liability, accuracy requires exact label-set match and macro-F1 averages the F1 scores of the four exceptions.

\section{Results and Discussion}
\label{sec:results}

\subsection{Main Results}
\label{sec:main_results}

\begin{table}[t]
\centering
\caption{Accuracy and macro-F1 by task and backbone (bold: best; underline: second best).}
\label{tab:main_results}
\setlength{\tabcolsep}{3pt}
\renewcommand{\arraystretch}{0.92}
\resizebox{\linewidth}{!}{%
\begin{tabular}{@{}l*{10}{c}@{}}
\toprule
 & \multicolumn{8}{c}{\textbf{LegalBench}}
 & \multicolumn{2}{c}{\textbf{PrivaCI-Bench}} \\
\cmidrule(lr){2-9}\cmidrule(l){10-11}
\textbf{Method}
& \multicolumn{2}{c}{\textbf{Hearsay}}
& \multicolumn{2}{c}{\textbf{Successor}}
& \multicolumn{2}{c}{\textbf{Abercrombie}}
& \multicolumn{2}{c}{\textbf{Pers. Jur.}}
& \multicolumn{2}{c}{\textbf{EU AI Act}} \\
\cmidrule(lr){2-3}\cmidrule(lr){4-5}
\cmidrule(lr){6-7}\cmidrule(lr){8-9}
\cmidrule(l){10-11}
 & Acc & F1 & Acc & F1 & Acc & F1
 & Acc & F1 & Acc & F1 \\
\midrule

\multicolumn{11}{@{}>{\columncolor{gray!15}}c@{}}%
{\textbf{Qwen3.5-9B}} \\

Direct
& .745 & .733
& .255 & \underline{.712}
& .579 & .511
& .700 & .619
& .813 & .808 \\

CoT
& .777 & .798
& .213 & .658
& \underline{.800} & .771
& \underline{.860} & .850
& .787 & .813 \\

Self-Refine
& .798 & .811
& .213 & .658
& .747 & .732
& \underline{.860} & .850
& .800 & .818 \\

Self-Consistency
& .787 & .804
& .255 & .679
& .789 & \underline{.785}
& \underline{.860} & \underline{.864}
& \underline{.824} & \underline{.833} \\

LLM+PYTHEN
& \underline{.809} & \underline{.817}
& \underline{.426} & .618
& .326 & .246
& .620 & .607
& .529 & .432 \\

\textbf{AGER (ours)}
& \textbf{.840} & \textbf{.840}
& \textbf{.468} & \textbf{.718}
& \textbf{.811} & \textbf{.789}
& \textbf{.900} & \textbf{.893}
& \textbf{.858} & \textbf{.852} \\

\midrule

\multicolumn{11}{@{}>{\columncolor{gray!15}}c@{}}%
{\textbf{Llama-3.1-8B-Instruct}} \\

Direct
& \underline{.649} & \underline{.545}
& .340 & .684
& .411 & .342
& \underline{.580} & .367
& .598 & .578 \\

CoT
& .500 & .427
& \underline{.404} & \underline{.716}
& \underline{.432} & .402
& \underline{.580} & \underline{.566}
& .758 & .766 \\

Self-Refine
& .553 & .522
& .319 & .689
& .421 & \textbf{.441}
& .440 & .453
& .527 & .519 \\

Self-Consistency
& .543 & .489
& .340 & .664
& \underline{.432} & .398
& .540 & .551
& \underline{.802} & \underline{.811} \\

LLM+PYTHEN
& .447 & .324
& .319 & .435
& .347 & .235
& .420 & .296
& .427 & .325 \\

\textbf{AGER (ours)}
& \textbf{.681} & \textbf{.680}
& \textbf{.532} & \textbf{.807}
& \textbf{.442} & \underline{.418}
& \textbf{.640} & \textbf{.571}
& \textbf{.853} & \textbf{.850} \\

\bottomrule
\end{tabular}%
}
\end{table}

AGER achieves the highest accuracy in all ten task--model settings and the highest macro-F1 in nine (Table~\ref{tab:main_results}). The exception is Llama on Abercrombie, where Self-Refine has higher macro-F1 (.441 vs.\ .418). Accuracy gains over the strongest baseline range from 1.1 to 12.8 percentage points. The largest gain is on successor liability with Llama (25 vs.\ 19 correct out of 47).

On EU AI Act, AGER improves over Self-Consistency by 3.3 and 5.1 points with Qwen and Llama, respectively. Pooled over all 736 test cases (450 from EU AI Act), AGER reaches 82.7\% accuracy (609 correct) with Qwen and 74.3\% (547 correct) with Llama, compared with 78.1\% and 67.4\% for Self-Consistency, the strongest pooled baseline. AGER uses at most three LLM calls per case versus five for Self-Consistency.

With the same rule cards, AGER also outperforms LLM+PYTHEN in accuracy in all ten settings. The largest gap is on Abercrombie with Qwen (77 vs.\ 31 correct out of 95). Because both systems execute the same rules exactly, this gap suggests that evidence handling matters: AGER keeps unknowns, reinspects selected facts, and tracks assumptions instead of treating all missing facts as false.

\subsection{Component Ablation}
\label{sec:ablation}

With Qwen3.5-9B, we hold extraction, cards, decoding, and the default policy fixed while disabling verification, resolution, or both. When resolution is off, the targeted default assigns $Q$ directly. Full AGER improves over no reinspection by 6.4 points on hearsay (79 vs.\ 73 correct) and 6.0 on personal jurisdiction (45 vs.\ 42). Either mode alone performs worse than no reinspection (Table~\ref{tab:ablation}).

\begin{table}[!ht]
\centering
\caption{Component ablation with Qwen3.5-9B (\#: correct predictions).}
\label{tab:ablation}
\small
\setlength{\tabcolsep}{4pt}
\renewcommand{\arraystretch}{1.0}
\begin{tabular}{@{}lcccccc@{}}
\toprule
\textbf{Configuration}
& \multicolumn{3}{c}{\textbf{Hearsay}}
& \multicolumn{3}{c}{\textbf{Pers. Jur.}} \\
\cmidrule(lr){2-4}\cmidrule(l){5-7}
& Acc & F1 & \# & Acc & F1 & \# \\
\midrule
\textbf{Full AGER}
& \textbf{.840} & \textbf{.840} & \textbf{79}
& \textbf{.900} & \textbf{.893} & \textbf{45} \\
No reinspection
& .777 & .776 & 73 & .840 & .826 & 42 \\
No verification
& .745 & .744 & 70 & .820 & .796 & 41 \\
No resolution
& .734 & .733 & 69 & .820 & .796 & 41 \\
\bottomrule
\end{tabular}

\end{table}

The observed complementarity may arise from sequential refinement: if verification leaves a case undecided, resolution can recover evidence before defaulting. With the same cards and no reinspection, the pipeline matches CoT on hearsay (77.7\%) and trails it on personal jurisdiction (84.0\% vs.\ 86.0\%). With both modes, AGER exceeds CoT on both tasks.

\subsection{Target-Selection Analysis}
\label{sec:target_analysis}

Table~\ref{tab:target_selection} varies only target selection. All-Fact revisits every eligible atom. Random samples eligible atoms without replacement, matching the certificate-guided target count at each stage in the current evidence state.

\begin{table}[!ht]
\centering
\caption{Target selection with Qwen3.5-9B. Atoms and tokens are per-case means. Random averages ten seeds. Bold: best accuracy and F1.}
\label{tab:target_selection}
\setlength{\tabcolsep}{3.5pt}
\renewcommand{\arraystretch}{1.0}
\begin{tabular}{@{}l*{4}{r}@{\hspace{10pt}}*{4}{r}@{}}
\toprule
\textbf{Strategy}
& \multicolumn{4}{c}{\textbf{Hearsay} ($n{=}94$)}
& \multicolumn{4}{c}{\textbf{Pers. Jur.} ($n{=}50$)} \\
\cmidrule(lr){2-5}\cmidrule(l){6-9}
& Acc & F1 & Atoms & Tokens
& Acc & F1 & Atoms & Tokens \\
\midrule
No reinspection
& .777 & .776 & 0.0 & 1730
& .840 & .826 & 0.0 & 1943 \\
All-Fact
& .819 & .814 & 2.5 & 3417
& \textbf{.900} & \textbf{.893} & 2.6 & 3892 \\
Random
& .833 & .831 & 1.9 & 3190
& .888 & .880 & 1.8 & 3565 \\
\textbf{Certificate (AGER)}
& \textbf{.840} & \textbf{.840} & 1.9 & 3203
& \textbf{.900} & \textbf{.893} & 1.8 & 3569 \\
\bottomrule
\end{tabular}
\end{table}

Certificate-guided selection matches or exceeds All-Fact in accuracy and macro-F1 while revisiting 24--31\% fewer atoms and using 6--8\% fewer tokens. Compared with budget-matched Random, its observed accuracy is 0.7 and 1.2 percentage points higher on hearsay and personal jurisdiction, respectively. On these two tasks, selective reinspection thus reduces cost without losing accuracy relative to exhaustive reinspection.

\section{Conclusion}
\label{sec:conclusion}

AGER uses certificates and decision-relevant unknowns to guide targeted evidence reinspection. Across five tasks and two open-weight backbones, it achieves the highest accuracy in all ten settings. On two ablation tasks, combining both reinspection modes improves accuracy over no reinspection, and certificate-guided selection matches or exceeds exhaustive reinspection with fewer atoms and tokens. These findings show that formal explanations can guide evidence refinement in neuro-symbolic reasoning.

\paragraph{Limitations.}
The ablations cover two tasks and one backbone. We did not test the small observed gains over budget-matched Random for statistical significance or analyze case-level transitions between modes. The prompting baselines differ from AGER in rule inputs and call budgets. The model-generated rule cards lack expert review, quotation matching does not establish semantic support, and verification can repeat extraction errors. Final certificates may depend on assumptions or unreinspected facts.

\paragraph{Responsible use.}
AGER is a research prototype, not legal advice. Decisions affecting people's rights require qualified legal review of the rule, evidence, and assumptions.

\begin{credits}
\subsubsection{\ackname}
This work was supported by NSERC Discovery Grant
No.\ RGPIN-2025-04478 and NSERC Discovery Supplement Award
No.\ DGECR-2025-00129.
\end{credits}

\bibliographystyle{splncs04}
\bibliography{references}
\end{document}